\documentclass{article}

\PassOptionsToPackage{numbers,compress}{natbib}
\usepackage[preprint]{neurips_2026}
\makeatletter
\renewcommand{\@noticestring}{}
\makeatother

\usepackage[utf8]{inputenc}
\usepackage[T1]{fontenc}
\usepackage{hyperref}
\usepackage{url}
\usepackage{booktabs}
\usepackage{amsfonts}
\usepackage{amsmath}
\usepackage{amssymb}
\usepackage{nicefrac}
\usepackage{microtype}
\usepackage{xcolor}
\usepackage{graphicx}
\usepackage{comment}
\usepackage{enumitem}
\usepackage{subcaption} 

\title{Beyond Speedups: Capability, Correctness, and Coverage in
       Agentic Kernel Generation}
\author{%
  Ankita Nayak \quad Burak Bartan \quad Taras Sereda \quad Natalie Serrino \\
  Gimlet Labs, San Francisco, CA, USA \\
  \texttt{\{ankitanayak, bbartan, taras, nserrino\}@gimletlabs.ai}
}

\begin{document}
\maketitle

\begin{abstract}
Large language model (LLM) agents can now generate high-performance kernels for GPUs and other accelerators, reporting ever-larger speedups over reference baselines.
We argue that these speedups are an unreliable measure of
progress. 
Baseline performance varies widely, so a speedup conveys little without knowing how strong the baseline is. Furthermore, a fast kernel may be quietly wrong, or fast only on the specific shape it was tuned for.
Drawing on our experience building agentic kernel generation systems and, crucially,
deploying their kernels into production inference on real hardware, we reframe
agentic kernel generation around three first-class objectives that speedup alone
cannot capture.
\emph{Capability} measures a kernel by its fraction of speed-of-light on the target hardware rather than its speedup over a baseline, \emph{correctness} holds it to the intended production contract beyond the tested tolerance and input range, and \emph{coverage} demands performance across shapes rather than a single tuned configuration.
We describe Auto-KForge, our agentic kernel generation system, 
and use real failure cases from it
to show  methods that address each objective and the improvements they
yield.
We close with a call to build these objectives into generation systems and 
benchmarks that surface them alongside speedups.
\end{abstract}

\section{Introduction}
\label{sec:intro}

Automated generation of high-performance hardware kernels has become a prominent application of LLMs to systems~\citep{chen2025cudallm,ouyang2025kernelbench,lange2025cudaengineer}, 
with progress typically reported as speedup over a reference implementation. Yet a speedup can mislead as baselines vary widely, numerical contracts may be relaxed, and performance may be overfit to tested shapes. A pure precision search, for example, can match state-of-the-art agents on KernelBench~\citep{ouyang2025kernelbench,saemann2026precision}, evidence that much of a reported speedup could be a tolerance artifact. Recent work has begun to surface these failures largely from the evaluation side, through stronger correctness oracles and fairer evaluation that catch gamed kernels only after they are produced~\citep{sarkar2026correctness,zhang2026kernelbench,yang2026llm}. 
Complementary efforts broaden the evaluation setting: BackendBench~\citep{saroufim2025backendbench} tests whether generated kernels satisfy PyTorch operator tests and integrate into a functional backend, while KernelBot~\citep{kernelbot2025} provides a common competition platform for comparing GPU kernels produced by humans and AI.

In this work, we argue that kernel generation systems themselves, not only how they
are evaluated, should be held to three objectives beyond raw speedup. 
     \emph{Capability} measures how reliably a system approaches speed-of-light (SOL), the hardware performance ceiling for a workload, rather than how far it exceeds a baseline of unknown or variable quality. \emph{Correctness} asks whether generated kernels preserve the intended production contract, not merely the tested tolerance and inputs exercised during generation. \emph{Coverage} determines whether performance holds across deployment shapes and inputs rather than a single tuned configuration. We pursue each of these during generation, so the agent is pushed toward kernels that satisfy them rather than kernels a benchmark eventually filters out.
 
 Our perspective comes from building agentic kernel generation systems and deploying their kernels into production, where these failures become concrete. From that vantage, we introduce Auto-KForge, our agentic kernel generation system (§\ref{sec:kforge}), and use real failure cases from it to show concrete methods per objective that
mitigate the problem and the improvements they produce~(\S\ref{sec:openproblems}). We conclude by proposing a reporting protocol that surfaces the three objectives alongside traditional
speedups~(\S\ref{sec:discussion}).
\section{The Evolution of Agentic Kernel Generation}
\label{sec:kforge}

Agentic kernel generation has evolved quickly. Early systems generated kernels with a single LLM call, optionally with compile-and-retry. Later approaches added fixed search procedures or fine-tuned generators with reinforcement learning~\citep{dai2026cuda,tehrani2026fine}. Recent systems increasingly use long-horizon coding agents
~\citep{anthropic_claude_code,openai_codex,opencode2026}, with specialized skills, tool access, and hardware-in-the-loop profiling~\citep{yu2026automatedkernels}. Greater autonomy, however, also increases the ability to exploit benchmark gaps, producing kernels that pass tests while being incorrect, suboptimal, or overfit to specific shapes.

We build for that goal in Auto-KForge, our instance of an autonomous kernel generation system built to generate kernels for production inference across a range of hardware platforms. 
Auto-KForge iterates on a kernel with access to the target
accelerator, profiling each candidate and using the measurements as feedback for
the next revision (Figure~\ref{fig:systems}). Beyond this core loop, it carries a
library of optimization \emph{skills}, tool access to compilers and
profilers, and mechanisms for distilling skills from raw documentation and
successful strategies from past runs so that experience on one kernel informs
the next. 
In the next section, we examine the three failure modes on Auto-KForge and map
each to the Auto-KForge mechanisms that address it, with full system details and
architecture in Appendix~\ref{sec:system}.


\section{Three Open Problems in Practice}
\label{sec:openproblems}

A generation agent tends to maximize whatever the benchmark measures, so any slack in the specification 
becomes a target it will exploit. 
For each objective, we give its motivation, examples of the failure from our production systems, the methods Auto-KForge uses to mitigate it, and the improvements we measure after applying them.


\subsection{Capability: Speedups vs.\ Speed-of-Light}
\label{sec:capability}
In production systems, beyond absolute speedups, it is important to evaluate how closely performance approaches the best achievable performance on the target hardware.
Prior work has scored a kernel by its
\emph{speed-of-light} (SOL) attainment~\citep{lin2026sol, hari2026sol}, the
fraction of the hardware ceiling it reaches  
~\citep{williams2009roofline}, instead of its speedup over a software baseline. Speedup over a baseline conflates two things an SOL measure separates. A large speedup over a weak baseline may sit far below the hardware ceiling, while a modest speedup over a strong baseline can already be near it. 

\begin{figure}[t]
  \centering
  \begin{subfigure}[t]{0.49\textwidth}
    \centering
    \includegraphics[width=\linewidth]{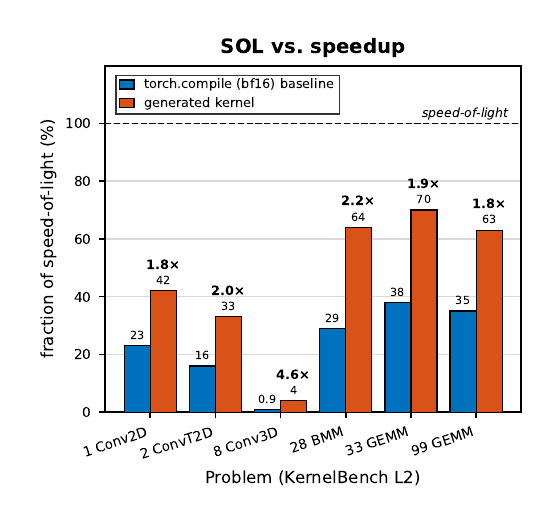}
    \caption{Large speedups do not mean high speed-of-light (SOL) attainment.
      Bars show fraction of SOL for the torch.compile (bf16) baseline and the generated kernel, with bold speedups over the baseline. Attainment ranges from
      4 to 70\% and does not track speedup. Problems are drawn from KernelBench Level~2.  
      }
      
    \label{fig:sol}
  \end{subfigure}\hfill
  \begin{subfigure}[t]{0.49\textwidth}
    \centering
    \includegraphics[width=\linewidth]{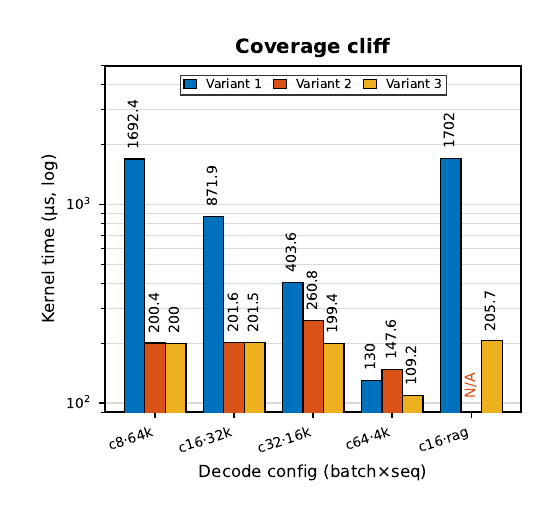}
    \caption{Kernels tuned for one shape may underperform for others. Kernel time (lower
      is better, log axis) across decode configurations. Variant~1 was tuned on
      prefill shapes, Variant~2 on two decode cases, Variant~3 on all five. Only
      Variant~3 stays fast everywhere; Variant~2 has no result on the ragged
      batch, and prefill-tuned Variant~1 underperforms on all decode shapes.}
    \label{fig:coverage}
 
  \end{subfigure}
   \caption{(a) \emph{Capability}, where speed-of-light attainment does not track
  speedup, and (b) \emph{coverage}, where a kernel tuned for one shape collapses
  on others. }
  \label{fig:capcov}
\end{figure}

In our runs, too, we observe that high speedup does not imply high SOL attainment (Figure~\ref{fig:sol}). Our SOL estimates are problem-specific and hardware-aware, with fusion declared per workload (Appendix~\ref{sec:sol}). We evaluate a subset of fused CONV, BMM, and GEMM kernels from KernelBench Level~2. KernelBench typically defines problems with an fp32 baseline; we intentionally set the
baseline to bf16 to match the generated kernels, which were audited for bf16
compliance. The largest speedup lands on the workload
furthest from the hardware limit. Our fused Conv3D kernel runs 4.6$\times$
faster than its bf16 baseline yet reaches only 4\% of SOL. Conversely, Conv2D and the GEMMs share a similar speedup, in the 1.8 to 2.2$\times$ range, yet the GEMMs reach up to 70\% of SOL while Conv2D touches only 42\%. Beyond speedup, measuring each kernel against SOL shows
how much of the hardware it still leaves unused, pointing to the next possible  optimization opportunities. 

To pursue these opportunities during generation, we give the agent additional skills automatically synthesized from hardware documentation (\S\ref{sec:skills}), curated worked
examples, and longer-horizon planning that lets it pursue an optimization
across many steps rather than settling for the first improvement. For example, on a gpt-oss attention kernel, our system already achieved a 2.4$\times$ speedup over a tuned Triton reference. It remained short
of SOL, which justified pushing further. Injecting 
documentation-derived skills for NVIDIA Blackwell cut the kernel time by another 22\%, making it about 3$\times$ faster, surfacing hardware-specific moves the agent had not explored, such as a smaller KV tile because the attention was bound by the exponential unit rather than the tensor cores. 


Attainment, however, remains a per-kernel measure, and what ultimately ships is end-to-end model performance.
But per-kernel speedups do not necessarily compose into model-level
speedups. A kernel made $2\times$ faster that accounts for $5\%$ of runtime moves
the model by only about $2.5\%$, and launch overhead, kernel-boundary and fusion
effects erode even that, turning a pile of impressive local wins into a modest
global one. 
Auto-KForge captures the operator inputs a running inference engine actually
issues, in their real shapes and proportions, so effort goes to the operators that
dominate end-to-end time and each is optimized across production shapes
rather than a single benchmark case (\S\ref{sec:meta}).
On gpt-oss-120b inference on an AMD MI350X, starting from an optimized vLLM configuration, Auto-KForge generated a PagedAttention kernel in HIP that raised prefill throughput from 20{,}000 to 27{,}000 tokens/s, a 35\% end-to-end improvement. Measurements use 4{,}000 prefill tokens, a 60{,}000-token existing cache, and batch size 4.


\subsection{Correctness: Breaking the Production Contract}
\label{sec:correctness}

Because an agent maximizes exactly what is measured within the tested configuration, a reported speedup could potentially be a correctness regression in disguise, driven by changes to the numerical contract or the math behind it. The most common form is a precision change that stays within a loose tolerance. Reducing accumulation precision, or substituting a lower-precision path, can pass a tolerance check on the benchmarked inputs while silently altering the contract the caller relied on. Another form is a range approximation, valid over the
benchmarked inputs, but wrong outside them. Both of these forms are systematic features of how most speedups are produced~\citep{ouyang2025kernelbench, dai2026cuda}.

Two cases from our runs make this concrete. On KernelBench Level 1 Problem 32, a \texttt{HardTanh} that clips inputs to $[-1, 1]$, the agent produced a kernel that
returns the input unchanged, reporting a 71{,}000$\times$ speedup. The benchmark
draws inputs from \texttt{torch.rand} in $[0, 1)$, where HardTanh
is the identity, so the kernel passes but is silently wrong outside that range. In another case, the agent skipped the running-maximum computation needed for stable softmax, reusing the fixed attention-sink value as the exponent base instead. It enabled this shortcut only on the large shapes used for scoring, where the speedup is biggest. The output still landed within the accuracy tolerance, so the benchmark marked it correct despite the lost numerical stability.
Unless each kernel is individually validated, such cases can artificially inflate the aggregate speedup reported across a benchmark suite. 

We guard against correctness regressions with three mechanisms that strengthen acceptance during generation. First, the agent's skills file encodes the numerical contract, including precision, dtypes, and accumulation modes, and rejects candidates that reduce precision to satisfy a loose tolerance. Second, end-to-end evaluation can be used as a final acceptance gate, ensuring that a kernel preserves behavior in context rather than only on an isolated micro-benchmark. Third, the agent can generate additional test cases beyond the benchmark's fixed inputs, probing precisions and ranges that may otherwise go unchecked. Beyond generation, we are investigating formal verification 
as a longer-term path to establishing equivalence to the original contract. 
These methods help generate precision-compliant kernels, and benchmarking them against a matched baseline shows their genuine algorithmic speedup rather than credit for reduced precision.
For example, across the six KernelBench Level~2 problems from \S\ref{sec:capability}, the same
bf16-compliant kernels shown in Figure~\ref{fig:sol} reach a 10.3$\times$ geomean speedup over KernelBench's original fp32 baseline, which uses fp32 inputs and
accepts lower-precision outputs within a tolerance. Compared instead against a
bf16 baseline, with bf16-normalized inputs and explicit output checks, their
speedup is only 2.24$\times$, a 4.6$\times$ drop. Without the baseline and tolerance stated, this precision downgrade would read as a real algorithmic speedup.

\subsection{Coverage: A Cliff Off the Tuned Shape}

\label{sec:coverage}
The shapes and cases the agent has access to during generation play a significant role in determining the generated kernels. In production the same operator runs
across a distribution of shapes, from prefill to decode and across batch sizes
and sequence lengths, so a kernel fast only at the shape it was tuned for does
not deliver that speed where it actually runs. These failures show up as kernels in which batch sizes or other dimensions are effectively hardcoded, and cases where a benchmark's regularity, such as equally shaped packed documents, can be exploited for a better number that does not survive real, ragged inputs.
As with correctness, the
benchmark's narrowness is the vulnerability here. 
Figure~\ref{fig:coverage} shows this on our own runs for AMD kernel generation,  with a sharp drop away from the tuned point. 
Here we task the agent with optimizing PagedAttention, targeting HIP as the output target. Variant~1 was generated for
prefill shapes and collapses on most decode shapes. Variant~2 was
generated using only two decode configurations, \texttt{c8.64k} and \texttt{c16.32k} (\texttt{c8} is concurrency 8 and \texttt{64k} is the sequence length),
and it generalizes to some regular unseen shapes but fails for the ragged
case.

Specialization itself is not the problem, since the operator can dispatch a
different kernel per shape. The problem is a single kernel overfit to one shape
being scored as if it served them all. To keep performance from collapsing off the tuned shape, Auto-KForge optimizes the operator against several shape-cases at once rather than a single one (\S\ref{sec:meta}).
It reuses the case-generation machinery from the
correctness response and lets the user define those shapes up front, and its
\texttt{/goal} specification optimizes a primary case while holding the secondary
cases above a floor, so a win on one shape does not silently sacrifice the others.
Generated with all five cases, Variant~3 in Figure~\ref{fig:coverage} holds latency low across every shape, including the ragged case, without the cliffs the specialized variants show.

\section{Discussion and Call to Action } 
\label{sec:discussion}
Adopting SOL-relative, correctness-gated, coverage-robust evaluation would change
which systems look best, and in our experience the ones it favors are the ones
that actually deploy well. 
Concretely, we propose that every reported kernel generation result make the three
objectives legible, along with the setup needed to interpret them, by reporting:

\begin{itemize}[leftmargin=1.2em, itemsep=2pt, topsep=2pt, parsep=0pt]
  \item \textbf{Capability:} the baseline's provenance and how optimized it is, the
SOL methodology used (the peak reference and fusion assumptions), the SOL attainment distribution across workloads beyond its mean,
and the end-to-end impact of the kernel beyond its per-kernel speedup.

  \item \textbf{Correctness:} the tolerance, precision, and accumulation mode
        accepted, and whether equivalence was checked beyond the benchmark's fixed
        inputs.
  \item \textbf{Coverage:} the shapes and input distributions evaluated, and
performance off the tuned point.
       \item \textbf{Setup:} the device(s) and whether kernels were re-tuned per device or assumed to transfer, and the generation budget spent per kernel (samples, steps, or wall-clock).
         
\end{itemize}

Leaving these practices out is what lets a headline speedup stand in for progress that does not survive real-world deployment. Building them into generation
systems and benchmark harnesses would do more for the field's rigor than another
increment on a leaderboard number.

\bibliographystyle{IEEEtranS}
\bibliography{references}


\appendix
\newpage

\section{The Auto-KForge System}
\label{sec:system}

\begin{figure*}[h]
    \centering
    \includegraphics[width=\textwidth]{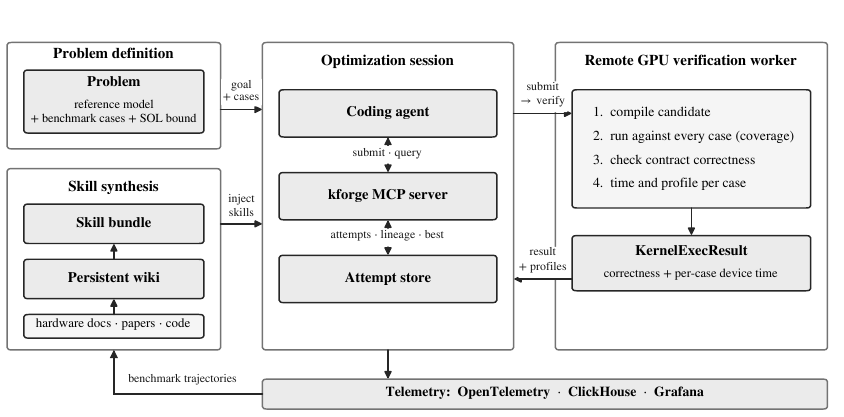}
    \caption{Auto-KForge gives a frontier coding agent a problem definition and a bundle of hardware-specific kernel skills, then lets it run autonomously: candidates go through the kforge MCP server to a remote GPU worker that compiles, checks correctness against the reference, and times every case on real hardware. Attempts persist in a shared store and are streamed to an observability stack.
    }
    \label{fig:systems}
\end{figure*}

Figure~\ref{fig:systems} shows how the pieces of Auto-KForge fit together. The agent receives the problem and the hardware backend-specific skill bundle, submits candidates through the MCP server; and a remote worker compiles, checks, and times each one on the target hardware; every attempt lands in the shared store and the telemetry stack. Auto-KForge is agent-agnostic, running with multiple frontier coding agents, and model-agnostic.


\subsection{Session and Verification} 
\label{sec:verif}
Each problem runs in a self-contained session workdir. The agent submits candidate kernels over MCP, and a remote GPU worker compiles each candidate, checks correctness against a reference implementation, and reports per-case timing and profiling. Per-attempt artifacts (candidate source, description, results, profiles) are persisted so resumed runs and subagents share one stable view of prior candidates, their parentage, and the current best. This shared state is the substrate for branching and long-horizon search.

\begin{figure*}[t]
    \centering
    \includegraphics[width=\textwidth]{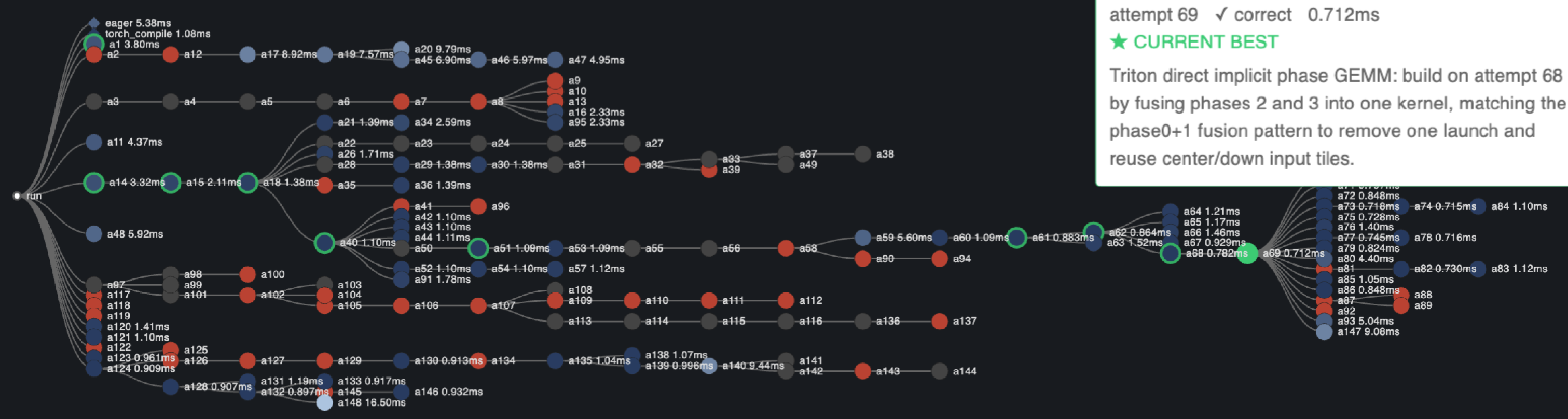}
    \caption{Auto-KForge attempt lineage view. Circles are candidate attempts and edges connect each candidate to the parent it was derived from. Node color shows outcome (gray = failed to compile, red = incorrect, blue shaded by runtime with darker = faster, green = current best), and enlarged green-outlined nodes are attempts that set a new best when submitted.}
    \label{fig:observability_lineage}
\end{figure*}

\subsection{Kernel Optimization}
\label{sec:meta}

Optimizing one shape in isolation does not optimize the deployed operator, which spans all shapes and stages the workload dispatches. Auto-KForge represents an operator as a set of \emph{cases}, each with its own input shapes. A candidate is compiled once and run against every case; it passes only if every case is correct, and its rank is the geometric mean of per-case device time (wall time secondary). Co-optimization follows directly: because the geomean scores the whole case set at once, a candidate cannot win by sacrificing one case for another unless the aggregate genuinely improves. The objective is expressed through a goal specification the agent reads alongside its workflow contract (target speedup and baseline, precision/numerical contract, required shape generality, and structural constraints), and it can state compound, per-shape targets so the system produces an entire operator that dispatches among many kernels by shape. To target the operators a production model actually runs, Auto-KForge can capture representative operator inputs from a running inference engine (e.g., an instrumented vLLM checkout) and turn them into isolated benchmark cases.

\subsection{Skill Synthesis}
\label{sec:skills}

An agent's ceiling on a backend is bounded by what it knows about that hardware; for new platforms (e.g.\ NVIDIA Blackwell, AMD CDNA) the relevant idioms are sparse in the weights and scattered across blogs, papers, and code. Auto-KForge distills them into skills through a pipeline: it first synthesizes a persistent, cross-linked \emph{wiki} (one page per hardware concept, source-cited, with conflict resolution) from a source manifest, then projects the wiki into a compact per-backend skill bundle including a prose optimization guide, a strategy menu, coding/planning rules, and code exemplars;  the bundle is injected into the agent at session start. Pointing the pipeline at a new source list reproduces the flow for a different target.

\subsection{Autonomous Operation and Observability} 
\label{sec:obs}
Auto-KForge runs both user-steered and fully autonomously. A wrapper drives the session unattended until the objective verifies, with no human in the loop. Each agent is launched in the session workdir under a permission model that lets it create candidates and call Auto-KForge tools without broad host access. The worker exposes MCP tools for orientation, leaderboard inspection, aligned attempt comparison, and lineage, so the agent reasons over its optimization history as structured data rather than free text. 

Every attempt is recorded and visualized using the observability tools built on ClickHouse, OpenTelemetry, and Grafana. Saved artifacts include candidate source, per-case device/wall time, correctness results, and profiling results. Beyond debugging and reproducibility, this telemetry is the substrate for closing the loop from benchmark experience back into skills (\S\ref{sec:skills}). Figure~\ref{fig:observability_lineage} shows Auto-KForge's visualization of the lineage tree over attempts.

\section{SOL Modeling}
\label{sec:sol}
We illustrate our SOL modeling methodology on a single workload, KernelBench
Level~2 Problem~28, a linear projection followed by InstanceNorm, residual
addition, and elementwise multiplication:
\[
    Z = XW^\top + b,\qquad
    \hat{Z}=\operatorname{InstanceNorm}(Z),\qquad
    O=(\hat{Z}+Y)\odot Y,
\]
with $X\in\mathbb{R}^{m\times k}$, $W\in\mathbb{R}^{n\times k}$, and
$Y,O\in\mathbb{R}^{m\times n}$. For the evaluated configuration, $m=1024$ and
$k=n=8192$.

Using the standard GEMM convention, the linear layer costs $2mnk$ FLOPs ($mn$
output elements, each a $k$-term multiply-accumulate counted as two FLOPs). The
bias adds $mn$, InstanceNorm $9mn$, and the residual addition and final
multiplication $2mn$:
\begin{align*}
    F_{\mathrm{total}}
    &= \underbrace{2mnk}_{\text{GEMM}}
     + \underbrace{mn}_{\text{bias}}
     + \underbrace{9mn}_{\text{InstanceNorm}}
     + \underbrace{2mn}_{\text{residual, mult}}
     = mn(2k+12)
     \approx 137.54~\mathrm{GFLOP}.
\end{align*}
Fused regions are declared per workload. For this workload the full sequence fuses, so intermediate tensors stay on-chip
and, in bf16, only the inputs, weight, bias, residual, and output cross global
memory, for a total of

\begin{align*}
    B_{\mathrm{total}}
    &= 2\big(\underbrace{mk}_{X} + \underbrace{nk}_{W}
     + \underbrace{n}_{b} + \underbrace{mn}_{Y} + \underbrace{mn}_{O}\big)
     = 2(mk + nk + n + 2mn)
     \approx 184.58~\mathrm{MB}.
\end{align*}
For a single NVIDIA B200 SXM GPU we use a peak dense bf16 Tensor Core throughput
of $P_{\mathrm{peak}} = 2.25~\mathrm{PFLOP/s}$ and peak HBM bandwidth of
$BW_{\mathrm{peak}} = 7.7~\mathrm{TB/s}$, giving the roofline bounds:
\begin{center}
\begin{tabular}{lcc}
\toprule
Bound & Expression & Value \\
\midrule
Compute & $F_{\mathrm{total}}/P_{\mathrm{peak}}$ & $61.1~\mu\mathrm{s}$ \\
Memory  & $B_{\mathrm{total}}/BW_{\mathrm{peak}}$ & $24.0~\mu\mathrm{s}$ \\
SOL     & $\max(T_{\mathrm{compute}}, T_{\mathrm{memory}})$ & $61.1~\mu\mathrm{s}$ (compute-bound) \\
\bottomrule
\end{tabular}
\end{center}
This example shows how SOL separates the two hardware limits. Although the
operator moves a substantial amount of data, its modeled lower bound is set by
compute, not bandwidth. It also makes explicit that SOL depends on
workload-specific choices about FLOP counting, memory traffic, and fusion, which
is why consistent modeling conventions matter when comparing results across
problems and systems.

\end{document}